\documentclass[11pt]{article}

\usepackage[utf8]{inputenc}
\usepackage[T1]{fontenc}
\usepackage[a4paper,margin=1in]{geometry}
\usepackage{amsmath}
\usepackage{booktabs}
\usepackage{array}
\usepackage{graphicx}
\usepackage{xcolor}
\usepackage{pgfplots}
\pgfplotsset{compat=1.18}
\usepackage{xurl}
\usepackage[hidelinks]{hyperref}
\hypersetup{
  pdftitle={Tiny Chess Networks Without Explicit Search},
  pdfauthor={Akrit Woranithiphong}
}
\usepackage{placeins}
\newcommand{\kw}{\,k}

\title{Tiny Chess Networks Without Explicit Search}
\author{Akrit Woranithiphong}
\date{December 2026}

\begin{document}
\maketitle

\begin{abstract}
Most chess engines use tree search to see many moves into the future, while top chess networks without it contain tens to hundreds of millions of weights.
Smaller sub-million searchless models before this drop sharply in strength, making it look like a network must reach a certain size to be able to play competently.
We show that is not always the case, and competent play holds up orders of magnitude smaller.
Our methods involve policy distillation, transformer-block looping, pruning with regrowth, and feature-engineered extra rule inputs.
Our networks range from 5\kw{} to 979\kw{}; at 8,499 weights or about 20.9\,KB in fp16 with a 1-bit mask, our network plays toe-to-toe against Stockfish's lowest setting (1320), and at 16,498 weights our model decisively beats Stockfish~1320 and plays toe-to-toe with Maia~1900.
\end{abstract}

\section{Introduction}
Modern chess engines play far beyond the strongest human grandmasters, starting from Deep Blue's famous win in 1997 against World Champion Garry Kasparov.
Alpha-beta engines such as Stockfish, and other Monte Carlo tree search (MCTS)-based engines such as AlphaZero~\cite{silver2018general} and Leela Chess Zero (Lc0), rely heavily on searching millions of positions per move, far beyond human calculation.

A chess network without explicit search, called ``searchless'' in prior work, is a network without a search tool that explicitly looks into future positions.
Most modern chess engines search many possible chess positions to look many moves ahead, while humans look ahead far fewer moves.
These networks operate closer to human chess, evaluating positions in their neurons by looking only at the current board position.
While previous top networks operated at grandmaster level with tens to hundreds of millions of weights~\cite{monroe2024mastering,ruoss2024grandmaster}, Ruoss et al.~\cite{ruoss2024grandmaster} concluded that strong supervised searchless play occurs only at large dataset and model scale.
Existing small models without search show a sharp decrease in Elo (Table~\ref{tab:others}), so it is thought that a sufficiently large network is required for competent play.
That is not always the case, and we push the size limit much further.
Here, we answer the question of where the floor of competent play is actually located, and how small a network without explicit search can become before its play collapses.

By removing search we force the model to hold all learned chess knowledge entirely in its parameters; limiting it to few parameters can help the network to generalize and pack known chess knowledge into a far lower-dimensional representation.
We map playing strength from 5\kw{} to 979\kw{} stored weights using policy distillation, weight reuse, and pruning.
Our networks beat several previous searchless networks using substantially fewer weights.
Even at 8\kw{}, our network beats 4.18\,M dkappe $32\times 4$; at 123\kw{}, our network beats 942\kw{} PAWN; and at 979\kw{}, our network falls just 33 and 54~Elo behind Ruoss et al.'s 9\,M and Lc0~$256\times 10$ networks which are $9\times$ and $21\times$ larger than its size.

\section{Setup and evaluation}

\subsection{Base representation and move selection}
\label{sec:base-repr}

Only the current board from the side to move's perspective is given to the network so playing from black or white looks identical.
There are 14 planes (6 of our piece planes and 6 opponent's, an all-ones plane, and an en passant plane) and 6 scalars (4 castling rights, a repetition flag, and the 50-move counter).
The rules engine provides the repetition flag and halfmove clock, and two repetition-mark planes for marked models as described in Section~\ref{sec:rules}, with no sequence of previous boards.
In our full method we add extra features computed from the rules (Section~\ref{sec:rules}).
The policy has 1,858 moves, the same as Lc0, with illegal moves masked, and at inference time the network makes one forward pass and plays the highest-scoring legal move.

\subsection{Primary evaluation}

Our network is evaluated against Stockfish~16 at 4 different levels: 1320, 1500, 1700, and 1900, at 40,000 nodes per move.
Each network plays a total of 500 games per Stockfish level per seed, playing from both sides, starting from 250 random 2-ply openings per seed and the Elo is fitted via the logistic MLE function.
We run through 3 seeds, namely 1, 2, 3 for evaluation while seeds 4, 5, 6 are kept for the final networks and later controls (Appendix~\ref{app:eval}).

\paragraph{Noise floor.} A Stockfish Elo noise of $\pm 9$~Elo was observed for one network and $\pm 13$~Elo for the difference between two networks on a single seed. To avoid ``inside the noise'' improvements, a 17-Elo difference bar was set.

\paragraph{Screening runs.} Before a full run, we do a short training run of 30,000 steps on 10\,M Lichess positions. Usually, only if the short training run shows a drop in held-out policy loss of at least 0.005 for dense networks and 0.010 for looped networks (with a few exceptions noted in Appendix~\ref{app:loops} and Table~\ref{tab:negative}) do we start a full run. However, for the pruned network, our parent ratio is picked from the one with the lowest held-out loss, except at 979\kw{}.

\subsection{Round-robin tournament}

Since Stockfish levels are not what other papers publish, we ran a deterministic round-robin tournament across multiple searchless networks.
We pin Lc0~T82's policy head at Ruoss et al.'s~\cite{ruoss2024grandmaster} published 2,292~Elo and fit ratings with BayesElo.
Each pair plays a total of 200 games, playing from both sides, starting from 100 fixed ECO openings.
A sole exception is made for Ruoss et al.'s 270\,M that only plays 2,200 games against 11 strong opponents due to the high inference cost.
We found our round-robin tournament to be fairly accurate near the top as our tournament places Ruoss et al.'s 270\,M at 2,298~$\pm 14$ matching their published 2,299~$\pm 15$~Elo (but 2,050 vs.\ 2,025~$\pm 18$ for their 9\,M).

\paragraph{Direct Maia matchups.} Bot-to-bot Elo cannot map directly to human Elo as Ruoss et al.~\cite{ruoss2024grandmaster} have shown bot-to-bot mapped to 2,299~Elo while the same 270\,M parameter network mapped to human Elo at 2,895. We tried mapping the Lichess bots to our scale but found a linear fit fails. Separately from the head-to-head round-robin tournament, we play directly against nine Maia opponents (three Maia~1 models and six Maia~3 settings)~\cite{mcilroy2020maia,csslab2026maia3}, each trained to mimic human play (Section~\ref{sec:maia}).

\subsection{Playability threshold}

There is no standard limit on how low a network's Elo can go while it continues to make legal moves.
We propose as a cutoff threshold that a network must score more than half the points against Stockfish's lowest \texttt{UCI\_Elo} setting (1320) over the three seeds combined (1,500 games).

\section{Method}
\subsection{Data and teacher}

Our 104\,M training positions came from one fourth of Lichess's CC0 evaluation dump with 50,000 positions held out for screening (Appendix~\ref{app:eval}).
We convert the 191\,M-parameter BT4 network (185\,M counted in our ONNX export) and label each base position with its policy output with 16-bit float precision without prior move history (Table~\ref{tab:audits} for repetition-marks labels).
Our student networks are then trained with cross-entropy on the teacher network's policy at temperature 2, with no value loss, since including value loss degrades network quality (Section~\ref{sec:nothelp}).

\subsection{Network}

\begin{figure}[htbp]
\centering
\resizebox{\textwidth}{!}{%
\begin{tikzpicture}[
  >=stealth,
  font=\footnotesize,
  stage/.style={draw=gray!60!black, fill=gray!7, rounded corners=3pt,
    line width=0.65pt, inner sep=5pt, align=center},
  proj/.style={draw=blue!55!black, fill=blue!5, rounded corners=3pt,
    line width=0.65pt, inner sep=5pt, align=center},
  inner/.style={draw=teal!70!black, fill=white, rounded corners=2.5pt,
    line width=0.65pt, inner sep=5pt, align=center},
  mom/.style={draw=orange!80!black, fill=orange!10, rounded corners=2.5pt,
    line width=0.65pt, inner sep=4.5pt, align=center},
]
  \draw[fill=teal!5, draw=teal!75!black, dashed, rounded corners=4pt, line width=0.8pt]
    (6.35, -0.08) rectangle (15.90, 3.74);
  \node[teal!70!black, font=\scriptsize\bfseries] at (11.12, 3.46)
    {Looped Shared Block ($L$ passes: 4 / 16 / 24)};

  \node[stage, minimum width=2.68cm, minimum height=1.85cm] (board) at (1.60, 2.25) {%
    \textbf{Board + Rules}\\[2pt]
    $64 \times 37$\\[2pt]
    {\scriptsize 14 base + 6 scalars}\\
    {\scriptsize + 15 rules + 2 marks}};

  \node[proj, minimum width=1.82cm, minimum height=1.30cm] (proj) at (4.86, 2.25) {%
    \textbf{Embed}\\[1pt]
    {\scriptsize Linear+ReLU}\\
    {\scriptsize + sq.\ emb.\ ($x_0$)}};

  \node[inner, minimum width=2.55cm, minimum height=1.35cm] (pin) at (8.40, 2.25) {%
    \textbf{Pass Input}\\[2pt]
    {\scriptsize $u_t = h_t + (x_0 + p_t)\,[t{>}0]$}\\
    {\scriptsize ($u_0 = h_0,\; p_0 = 0$)}};

  \node[inner, minimum width=4.15cm, minimum height=1.45cm] (blk) at (13.10, 2.25) {%
    \textbf{Pre-LN Transformer}\\[2pt]
    {\scriptsize MHA (225 offsets; rel.\ keys $\ge$123\kw{})}\\
    {\scriptsize $\to$ $4\times$ GELU FFN}\\
    {\scriptsize $\Delta_t = f(u_t) - u_t$}};

  \node[mom, minimum width=5.00cm] (mom) at (12.70, 0.56) {%
    \textbf{Heavy-ball momentum}\\[1pt]
    {\scriptsize $h_{t+1} = u_t + \alpha_t \Delta_t + \beta_t(h_t - h_{t-1})\,(\beta_0{=}0)$}};

  \node[stage, minimum width=3.20cm, minimum height=1.85cm] (head) at (18.90, 2.25) {%
    \textbf{Policy Head}\\[2pt]
    {\scriptsize LN $\to Q_{\text{from}} \cdot K_{\text{to}}$ (1,858)}\\
    {\scriptsize mask illegal $\to \arg\max$}\\[2pt]
    {\scriptsize\emph{(1 forward pass, no search)}}};

  \draw[->, thick, gray!65!black] (board.east) -- (proj.west);
  \draw[->, thick, gray!65!black] (proj.east) -- (pin.west);
  \draw[->, thick, teal!75!black] (pin.east) -- (blk.west);
  \draw[->, thick, teal!75!black] (blk.south) -- (13.10, 1.07);

  \draw[->, thick, orange!80!black]
    (mom.west) -| (pin.south);
  \node[orange!75!black, font=\scriptsize, anchor=east] at (8.30, 0.96) {$t \leftarrow t{+}1$};

  \draw[->, thick, gray!65!black]
    (mom.east) -- (16.40, 0.56) |- (head.west);
  \node[gray!60!black, font=\scriptsize, anchor=south] at (16.40, 2.34) {$h_L$};

  \draw[fill=orange!5, draw=orange!60!black, densely dashed, rounded corners=3pt, line width=0.65pt]
    (0.0, -1.02) rectangle (20.88, -0.34);
  \node[align=center, font=\scriptsize] at (10.44, -0.68) {%
    \textbf{Training only:}
    Lc0 BT4 policy distillation ($T{=}2$, no value head in final models) $\cdot$
    Muon + AdamW $\cdot$
    regrowth pruning ($2.84\times$--$5.2\times$ parent)};
\end{tikzpicture}%
}
\caption{Overview of our looped square transformer with input reinjection, learned momentum from pass~2, and an attention policy head without explicit search.}
\label{fig:arch}
\end{figure}
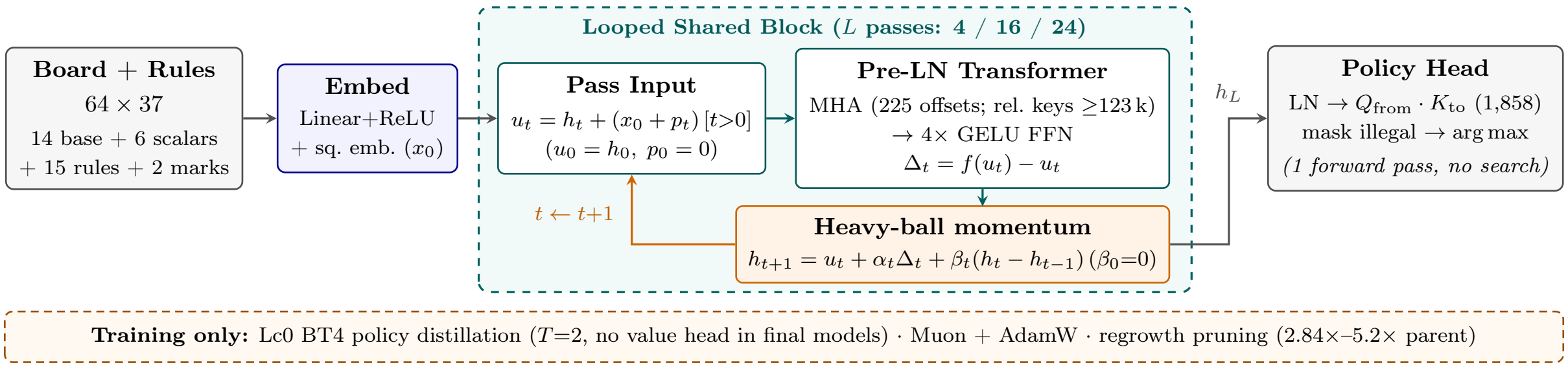

Our architecture uses a pre-LayerNorm transformer on 64 squares (Figure~\ref{fig:arch}) with GELU feed-forward layers of $4\times$ width and a learned scalar attention bias per head for each square offset.
We use the attention policy head of Lc0, where every move is evaluated by the query of its from-square and the key of its to-square.
For networks with 123\kw{} or more parameters, we add Shaw-style learned relative-position keys~\cite{shaw2018relative} shared across all blocks and heads over the 225 square offsets.
We leave them out below 123\kw{} because they did not help at 19\kw{}.

\subsection{Training}

We train our network with Muon~\cite{jordan2024muon} on transformer block matrices and use AdamW on the rest.
The learning rate is picked from running screening sweeps (Table~\ref{tab:negative}) and $3.2\times 10^{-2}$ is picked for 5\kw{}, 8\kw{}, and 16\kw{}, $1.6\times 10^{-2}$ is picked for 123\kw{} and carried over to dense 979\kw{}, and $8\times 10^{-3}$ is picked for looped 979\kw{}.
We first warm up the network over 2,000 steps, then we follow up with cosine decay to $10^{-5}$, weight decay 0.01, with batch size 1,024.
The networks are trained for a total of 234,000 steps with an exception of the 123\kw{} and 979\kw{} looped and pruned networks (plus the 468\kw{}-step dense 979\kw{} control in Tables~\ref{tab:maia} and~\ref{tab:h2h}), in which we ran 468,000.
For training runs at higher steps all methods are the same and are scaled up proportionally (except warmup, which stays at 2,000 steps).
After the training steps, we ran 15,000 final fine-tuning steps separately for the repetition marks on rated Lichess games from 1400 to 2200~Elo (Table~\ref{tab:audits}), since the Lichess evaluation dataset lacks previous move history.
Table~\ref{tab:recipe} shows the cumulative Elo gain of each component on a matched 16\kw{} ($\le$16,498-weight) ladder.

\begin{table}[htbp]
\centering
\caption{Step-by-step Stockfish-levels Elo along our matched 16\kw{} ladder capped at 16,498 weights.}
\label{tab:recipe}
\vspace{4pt}
\begin{tabular}{@{}lr@{}}
\toprule
Change & Elo / Gain \\
\midrule
\textit{Plain $3 \times 1$ baseline (Lichess Elite games, BT4 $T=2$, AdamW, 117\kw{} steps)} & \textit{995.3} \\
Lichess-evaluation positions (10\,M) in place of Lichess Elite games & $+143.6$ \\
Muon in place of AdamW & $+16.2$ \\
No value head or value target & $+64.0$ \\
Peak learning rate $3.2\times 10^{-2}$ in place of $10^{-3}$ & $+43.8$ \\
8 attention heads in place of 4 & $+29.0$ \\
Rule-computed inputs (5 feature groups) & $+63.8$ \\
104\,M in place of 10\,M positions (at 117,000 steps) & $-2.7$ \\
234,000 steps in place of 117,000 & $+2.5$ \\
\textit{Plain dense 16\kw{} baseline (16,475 weights)} & \textit{1,355.5} \\
Looping one wide block $\times 4$ with momentum (dense) & $+33.6$ \\
Regrowth pruning ($5.07\times$ parent $\to$ 16,498 weights) & $+82.9$ \\
Fine-tuned repetition marks ($+15$\kw{} steps) & $+10.0$ \\
\textbf{Looped pruned 16\kw{} network (marked, 16,498 weights)} & \textbf{1,482.0} \\
\bottomrule
\end{tabular}
\end{table}

\subsection{Inputs computed from the rules}
\label{sec:rules}

As an addition to the base representation in Section~\ref{sec:base-repr}, we add 9 extra planes and 6 extra scalars.
These include 2 attack planes for squares attacked by each side, 3 pin planes for our pinned pieces, opponent's pinned pieces, and pieces giving check, 2 move planes for our legal destination squares and opponent's pseudo-legal destination squares, and 2 attacker count planes, one per side.
For material, the 6 scalars are 5 per-piece-type count differences and 1 total material difference using textbook piece values.
With the relative-position keys included, dense 123\kw{} gains $+17.8$~Elo and dense 979\kw{} gains $+30.4$~Elo.
At 8\kw{} adding the rule inputs alone gives $+108.7$~Elo, at 16\kw{} gives $+63.8$~Elo, and at 123\kw{} gives $+0.5$~Elo (80,000~steps, 10\,M positions).
These results suggest that rule inputs matter more for smaller networks.
We add two repetition-mark planes (from and to) separately in a 15,000-step fine-tuning run and we split 15/85 marked and unmarked positions during this fine-tuning.
Adding the repetition marks improves larger networks like 979\kw{}, where they cut avoidable winning repetitions ($\ge +300$ centipawns) from 9 down to 0 and increase defensive saves from 4 up to 14.
On the unmarked base, there is no clear strength lost from this fine-tuning; thus, we decided to keep the repetition marks on our final networks (Appendix~\ref{app:eval}).

\subsection{Pruning while training}

The parent network around $5\times$ the target size is picked with the exception of 5\kw{} which is picked at $2.84\times$ and 8\kw{} at $3.67\times$.
Our pruning method starts by zeroing out the smallest weights every 2,000 steps through a cubic schedule~\cite{zhu2017prune}.
The pruning run starts at step 4,000 up to step 150,000 in a total of 234,000 steps, and is scaled proportionally for longer runs.

Applying pruning methods beats looped dense at similar parameter counts (Table~\ref{tab:main}).
Compared to uniform per-layer pruning, we apply sparsity allocation across layers by global RMS, attention offset biases, and gradient masking on zeroed weights.
Pruned weights are regrown by gradient magnitude as in RigL~\cite{evci2020rigging} and we apply regrowth for all pruned variants of the final networks.

\subsection{Looping}

A looped network executes its shared transformer block iteratively for multiple passes, re-injecting the input embedding and a learned per-pass vector at the beginning of each pass starting from pass~2.
Reusing the weights does not increase the parameter count. Instead, we trade extra compute for a wider block and deeper processing.
Table~\ref{tab:loops} shows that for plain 123\kw{}, the loss reduction is about half of the previous one for every doubling of the loop count.
To limit the deepest loop count, a screening bar of 0.010 is set, with an exception of 24~loops at 979\kw{} (Appendix~\ref{app:loops}).
Looping also stacks cleanly with pruning (Tables~\ref{tab:recipe} and~\ref{tab:main}).

In addition to standard loops, we also add scalars learned per iteration for heavy-ball momentum and the scaling of step sizes (Appendix~\ref{app:loops}).
The cosine similarity between pairs of the 64~square tokens by depth is still significantly below~1 at 16~loops (Figure~\ref{fig:loop-mech}, Appendix~\ref{app:loops}).
The overall context of the board is mixed on pass~1, and the 64~square tokens become less similar from pass~2 to pass~12 or~13, then rise slightly by pass~16.

\section{Results}

\subsection{The size curve}

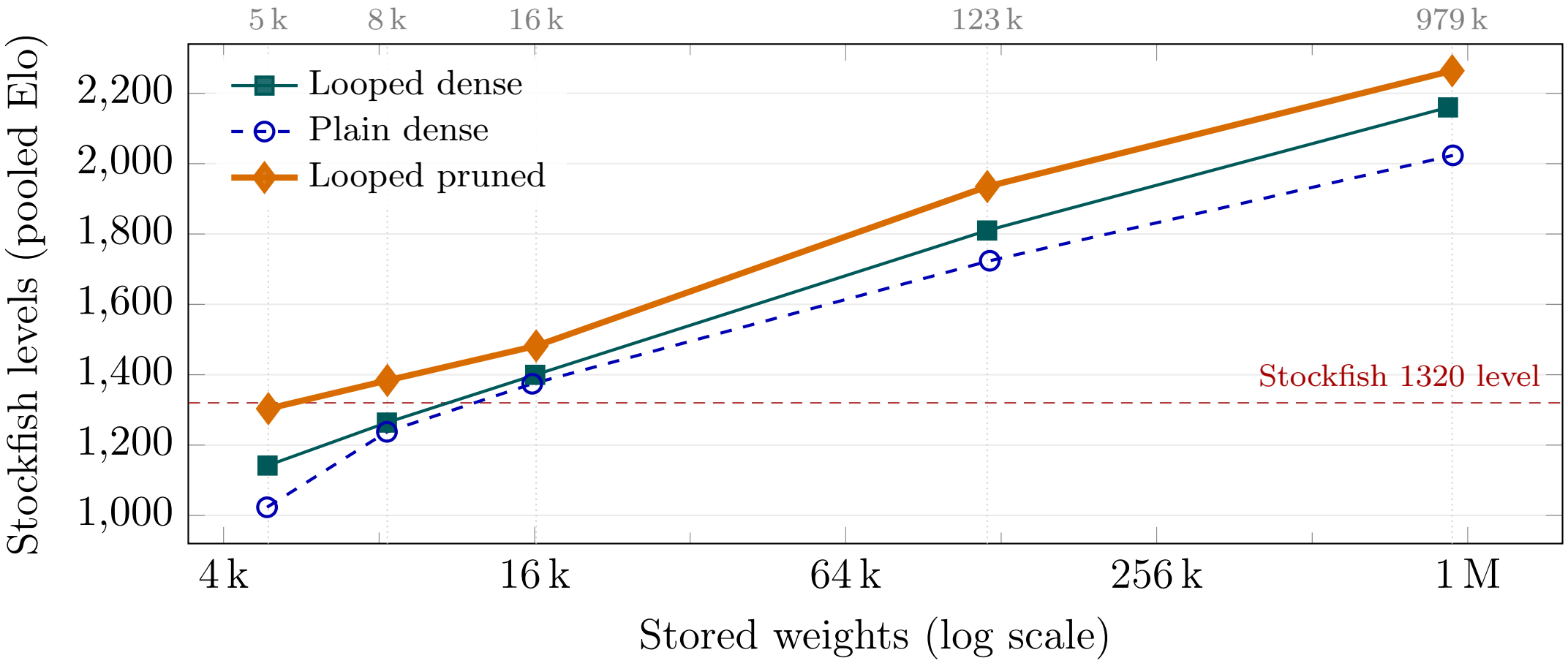
\begin{figure}[htbp]
\centering
\vspace{4pt}
\begin{tikzpicture}
\begin{axis}[
  width=0.88\textwidth, height=6.1cm,
  xmode=log, xmin=3500, xmax=1600000,
  ymin=920, ymax=2340,
  ymajorgrids=true,
  grid style={gray!15},
  xlabel={Stored weights (log scale)},
  ylabel={Stockfish levels (pooled Elo)},
  xtick={4096,16384,65536,262144,1048576},
  xticklabels={4\kw,16\kw,64\kw,256\kw,1\,M},
  minor xtick={8192,32768,131072,524288},
  ytick={1000,1200,1400,1600,1800,2000,2200},
  yticklabel style={/pgf/number format/1000 sep={\mathord{,}}},
  legend style={at={(0.02,0.98)}, anchor=north west, font=\footnotesize,
    draw=none, fill=white, fill opacity=0.88, text opacity=1},
  legend cell align=left,
  clip=false,
]
\foreach \x/\lab in {5000/5\kw, 8499/8\kw, 16498/16\kw, 123204/123\kw, 978570/979\kw}{
  \edef\tmp{\noexpand\draw[gray!35, densely dotted] (axis cs:\x,920) -- (axis cs:\x,2340);
    \noexpand\node[font=\noexpand\scriptsize, gray, above] at (axis cs:\x,2340) {\lab};}
  \tmp
}
\draw[red!60!black, densely dashed, opacity=0.75] (axis cs:3500,1320) -- (axis cs:1600000,1320);
\node[font=\scriptsize, red!65!black, anchor=south east] at (axis cs:1550000,1326) {Stockfish 1320 level};

\addplot[teal!70!black, thick, mark=square*, mark size=2.2pt] coordinates {
  (4982,1141.8) (8482,1264.0) (16428,1399.7) (123111,1810.0) (960234,2159.9)};
\addlegendentry{Looped dense}

\addplot[blue!70!black, thick, dashed, mark=o, mark size=2.4pt, mark options={solid, fill=white}] coordinates {
  (4971,1023.2) (8482,1237.7) (16212,1374.3) (124584,1724.0) (981572,2023.6)};
\addlegendentry{Plain dense}

\addplot[orange!85!black, ultra thick, mark=diamond*, mark size=3pt] coordinates {
  (5000,1303.4) (8499,1383.8) (16498,1482.0) (123204,1934.9) (978570,2264.2)};
\addlegendentry{Looped pruned}

\end{axis}
\end{tikzpicture}

\vspace{2pt}
{\footnotesize The dashed horizontal line is Stockfish~1320's rating, not the head-to-head playability test.}
\caption{Pooled Stockfish-levels Elo against stored weights from Table~\ref{tab:main}, with the dashed line at Stockfish~1320.}
\label{fig:sf}
\end{figure}

We observe approximately 110~Elo from doubling plain dense parameters, and a steeper drop in Elo below 16\kw{}, namely, a 215~Elo drop from 8\kw{} to 5\kw{} (Table~\ref{tab:main}, Figure~\ref{fig:sf}).
With pruning, looping, and repetition marks however, we see $+108$ to $+280$~Elo gains from 5\kw{} to 123\kw{} (using 468\kw{} steps at 123\kw{}), and $+241$~Elo at 979\kw{} ($+184.5$~Elo unmarked over a matched 468\kw{}-step dense run).
Pruning and looping do exceptionally well for tiny networks where they retain a steady Elo curve from 8\kw{} to 5\kw{} while a pure dense model drops sharply.

\begin{table}[htbp]
\centering
\caption{Pooled Stockfish-levels Elo across levels 1320 to 1900 and Lichess puzzle accuracy on 9,993~puzzles across all five size tiers.}
\label{tab:main}
\vspace{4pt}
\small
\begin{tabular}{@{}llrrr@{}}
\toprule
Size & Network & Stored weights & Stockfish levels & Puzzles \\
\midrule
5\kw   & dense                       & 4,971   & 1,023.2 & 28.5\% \\
5\kw   & looped dense $\times 4$     & 4,982   & 1,141.8 & 34.6\% \\
5\kw   & looped pruned $\times 4$    & 5,000   & 1,303.4 & 42.6\% \\
\midrule
8\kw   & dense                       & 8,482   & 1,237.7 & 38.3\% \\
8\kw   & looped dense $\times 4$     & 8,482   & 1,264.0 & 39.7\% \\
8\kw   & looped pruned $\times 4$    & 8,499   & 1,383.8 & 44.8\% \\
\midrule
16\kw  & dense                       & 16,212  & 1,374.3 & 46.3\% \\
16\kw  & looped dense $\times 4$     & 16,428  & 1,399.7 & 47.3\% \\
16\kw  & looped pruned $\times 4$    & 16,498  & 1,482.0 & 49.8\% \\
\midrule
123\kw & dense                       & 124,584 & 1,724.0 & 63.8\% \\
123\kw & looped dense $\times 16$    & 123,111 & 1,810.0 & 66.4\% \\
123\kw & looped pruned $\times 16$   & 123,204 & 1,934.9 & 71.0\% \\
\midrule
979\kw & dense                       & 981,572 & 2,023.6 & 77.2\% \\
979\kw & looped dense $\times 24$    & 960,234 & 2,159.9 & 81.6\% \\
979\kw & looped pruned $\times 24$   & 978,570 & 2,264.2 & 83.9\% \\
\bottomrule
\end{tabular}

\vspace{2pt}
{\footnotesize All five looped pruned rows include the 15,000-step repetition-marks fine-tuning, following 234,000 main steps from 5\kw{} to 16\kw{} and 468,000 main steps at 123\kw{} and 979\kw{}.}
\end{table}

\subsection{How small}

To locate where the network starts breaking down and losing competency, we sweep multiple networks against Stockfish~1320 (Stockfish's lowest setting) over 1,500 games.
At 5,000~weights, our best model falls well short at 39.5\%.
At 8,499~weights, the two training seeds play Stockfish~1320 near even at 50.03\% and 49.77\%, right at our 50\% threshold.
At 16,498~weights, our model decisively beats Stockfish~1320 at 63.0\%.

\subsection{Puzzles}

\begin{figure}[htbp]
\centering
\vspace{4pt}
\begin{tikzpicture}
\begin{axis}[
  width=0.88\textwidth, height=7.0cm,
  xmode=log, xmin=3500, xmax=900000000,
  ymin=25, ymax=105,
  ymajorgrids=true,
  grid style={gray!15},
  xlabel={Stored weights (log scale)},
  ylabel={Lichess puzzles solved (\%)},
  xtick={4096,16384,65536,262144,1048576,4194304,16777216,67108864,268435456},
  xticklabels={4\kw,16\kw,64\kw,256\kw,1\,M,4\,M,16\,M,64\,M,256\,M},
  minor xtick={8192,32768,131072,524288,2097152,8388608,33554432,134217728},
  ytick={30,40,50,60,70,80,90},
  yticklabel={\pgfmathprintnumber{\tick}\%},
  legend style={at={(0.02,0.98)}, anchor=north west, font=\footnotesize,
    draw=none, fill=white, fill opacity=0.85, text opacity=1},
  legend cell align=left,
  clip=false,
]
\foreach \x/\lab in {5000/5\kw, 8499/8\kw, 16498/16\kw, 123204/123\kw, 978570/979\kw}{
  \edef\tmp{\noexpand\draw[gray!45, densely dotted] (axis cs:\x,25) -- (axis cs:\x,105);
    \noexpand\node[font=\noexpand\scriptsize, gray, above] at (axis cs:\x,105) {\lab};}
  \tmp
}
\draw[orange!85!black, densely dashed, opacity=0.7] (axis cs:978570,83.9) -- (axis cs:194388936,83.9);
\node[font=\tiny, orange!80!black, anchor=north] at (axis cs:4500000,83.6) {$199\times$ smaller than T78};

\addplot[orange!85!black, ultra thick, mark=diamond*, mark size=3pt] coordinates {
  (5000,42.6) (8499,44.8) (16498,49.8) (123204,71.0) (978570,83.9)};
\addlegendentry{Ours (best per size)}
\addplot[only marks, gray!60, mark=*, mark size=1.8pt] coordinates {
  (116234,36.5)
  (867437,47.2) (867437,49.2) (867437,46.9)
  (942057,74.6)
  (3781896,58.6)
  (4184299,33.7) (4338039,41.7) (4600619,47.0) (5558187,51.6) (7284299,57.8)
  (8954240,86.2)
  (20204372,78.2)
  (85446958,91.1) (94638510,88.2) (102560950,91.4)
  (194388936,81.3)
  (185256238,93.5)
  (270000000,94.3)};
\addlegendentry{Outside networks}

\node[font=\scriptsize, gray!85!black, anchor=west] at (axis cs:140000,36.5) {pbaer};
\node[font=\scriptsize, gray!85!black, anchor=east] at (axis cs:700000,48.0) {Maia~1 1100--1900};
\node[font=\scriptsize, gray!85!black, anchor=west] at (axis cs:1150000,74.2) {PAWN};
\node[font=\scriptsize, gray!85!black, anchor=east] at (axis cs:3100000,59.4) {Lc0 T70};
\node[font=\scriptsize, gray!85!black, anchor=west] at (axis cs:5200000,33.7) {5 dkappe nets (4.2--7.3\,M)};
\node[font=\scriptsize, gray!85!black, anchor=east] at (axis cs:7200000,86.5) {Ruoss 9\,M};
\node[font=\scriptsize, gray!85!black, anchor=north] at (axis cs:20204372,76.8) {Lc0 256$\times$10};
\node[font=\scriptsize, gray!85!black, anchor=east] at (axis cs:64000000,92.4) {Lc0 512$\times$15 / BT3};
\node[font=\scriptsize, gray!85!black, anchor=east] at (axis cs:74000000,87.4) {Lc0 T82};
\node[font=\scriptsize, gray!85!black, anchor=north] at (axis cs:194388936,79.6) {Lc0 T78};
\draw[gray!55, thin] (axis cs:185256238,93.5) -- (axis cs:108000000,97.4);
\node[font=\scriptsize, gray!85!black, anchor=east] at (axis cs:112000000,97.8) {Lc0 BT4};
\node[font=\scriptsize, gray!85!black, anchor=south] at (axis cs:330000000,96.0) {Ruoss 270\,M};
\end{axis}
\end{tikzpicture}
\caption{Re-measured Lichess puzzle accuracy on 9,993~puzzles against stored weights from Tables~\ref{tab:main} and~\ref{tab:others}.}
\label{fig:puzzles}
\end{figure}
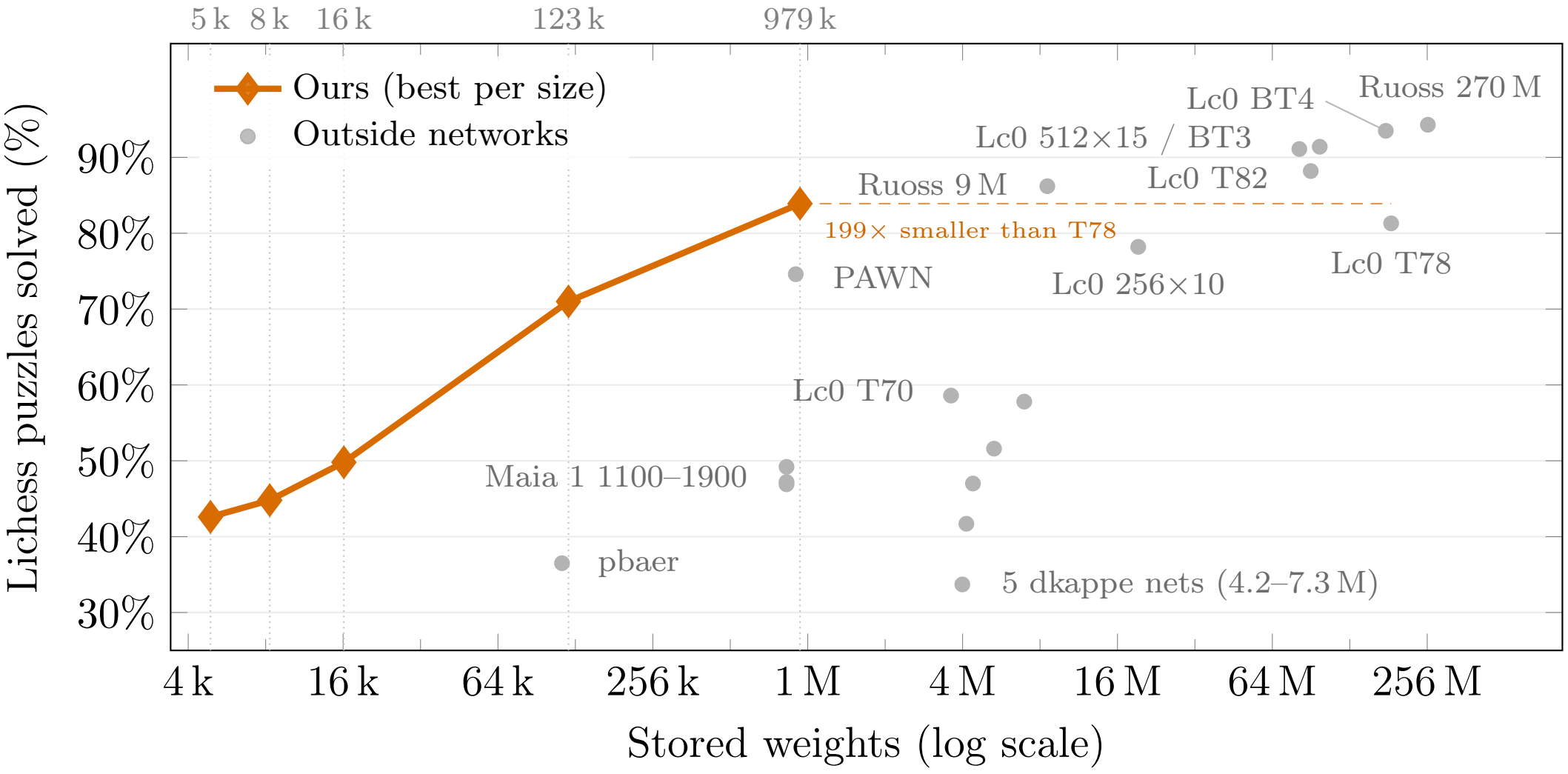

We took 9,993 Lichess tactical puzzles from Ruoss et al.'s~\cite{ruoss2024grandmaster} 10,000 puzzle test set with 7 invalid puzzles excluded as they are already drawn by threefold repetition.
Our networks perform relatively well for their size, with 979\kw{} scoring 83.9\% beating even the 194\,M parameter Lc0~T78 network that scores at 81.3\% (Figure~\ref{fig:puzzles}, Tables~\ref{tab:main} and~\ref{tab:others}).

The remaining 9,993 puzzles were compared with our 104\,M training pool, finding 313 overlapping puzzles.
Removing those overlaps does not decrease the score, and instead increases it slightly by 0.4 percentage points at 979\kw{}; we therefore keep them.

\subsection{Against other networks}
\label{sec:others}

In a deterministic round-robin bot tournament (Table~\ref{tab:others} and Figure~\ref{fig:main}), our networks perform well against similarly sized searchless networks, as our 979\kw{} network beats a similarly sized plain 942\kw{} PAWN by 329~Elo (275~Elo over PAWN with an external repetition filter), and consistently beats 3.8\,M Lc0~T70.
It only falls 33~Elo short of Ruoss et al.'s 9\,M and 54~Elo short of Lc0~$256\times 10$ which are $9\times$ and $21\times$ larger.
At 123\kw{}, our network beats plain PAWN 942\kw{} and beats pbaer (116\kw{}), a network close in size, by 489~Elo.
Even at 8\kw{} (8,499~weights), our network beats dkappe's 4.18\,M ($32\times 4$) network ($492\times$ more weights) and still beats pbaer's 116\kw{} network.

\begin{figure}[htbp]
\centering
\pgfmathsetmacro{\botmin}{1165}
\pgfmathsetmacro{\botmax}{2485}
\vspace{4pt}
\begin{tikzpicture}
\begin{axis}[
  width=0.88\textwidth, height=7.4cm,
  xmode=log, xmin=3500, xmax=900000000,
  ymin=\botmin, ymax=\botmax,
  ymajorgrids=true,
  grid style={gray!15},
  xlabel={Stored weights (log scale)},
  ylabel={Round-robin Elo (bot scale)},
  xtick={4096,16384,65536,262144,1048576,4194304,16777216,67108864,268435456},
  xticklabels={4\kw,16\kw,64\kw,256\kw,1\,M,4\,M,16\,M,64\,M,256\,M},
  minor xtick={8192,32768,131072,524288,2097152,8388608,33554432,134217728},
  ytick={1200,1400,1600,1800,2000,2200,2400},
  yticklabel style={/pgf/number format/1000 sep={\mathord{,}}},
  legend style={at={(0.02,0.98)}, anchor=north west, font=\footnotesize,
    draw=none, fill=white, fill opacity=0.85, text opacity=1},
  legend cell align=left,
  clip=false,
]
\foreach \x/\lab in {5000/5\kw, 8499/8\kw, 16498/16\kw, 123204/123\kw, 978570/979\kw}{
  \edef\tmp{\noexpand\draw[gray!45, densely dotted] (axis cs:\x,\botmin) -- (axis cs:\x,\botmax);
    \noexpand\node[font=\noexpand\scriptsize, gray, above] at (axis cs:\x,\botmax) {\lab};}
  \tmp
}
\addplot[orange!85!black, ultra thick, mark=diamond*, mark size=3pt] coordinates {
  (5000,1307) (8499,1371) (16498,1440) (123204,1774) (978570,2017)};
\addlegendentry{Ours (best per size)}
\addplot[only marks, gray!60, mark=*, mark size=1.8pt] coordinates {
  (116234,1285)
  (867437,1311) (867437,1383) (867437,1429)
  (942057,1688)
  (3781896,1790)
  (4184299,1331) (4338039,1425) (4600619,1484) (5558187,1575) (7284299,1662)
  (8954240,2050)
  (20204372,2071)
  (85446958,2259) (94638510,2292) (102560950,2303)
  (194388936,2135)
  (185256238,2376)
  (270000000,2298)};
\addlegendentry{Outside networks}
\node[font=\scriptsize, gray!85!black, anchor=east] at (axis cs:100000,1285) {pbaer};
\node[font=\scriptsize, gray!85!black, anchor=east] at (axis cs:760000,1311) {Maia~1 1100};
\node[font=\scriptsize, gray!85!black, anchor=east] at (axis cs:760000,1383) {Maia~1 1500};
\node[font=\scriptsize, gray!85!black, anchor=east] at (axis cs:760000,1434) {Maia~1 1900};
\node[font=\scriptsize, gray!85!black, anchor=west] at (axis cs:1120000,1686) {PAWN};
\node[font=\scriptsize, gray!85!black, anchor=west] at (axis cs:4400000,1790) {Lc0 T70};
\node[font=\scriptsize, gray!85!black, anchor=west] at (axis cs:6800000,1500) {5 dkappe nets (4.2--7.3\,M)};
\node[font=\scriptsize, gray!85!black, anchor=east] at (axis cs:7600000,2042) {Ruoss 9\,M};
\node[font=\scriptsize, gray!85!black, anchor=north west] at (axis cs:20500000,2056) {Lc0 256$\times$10};
\node[font=\scriptsize, gray!85!black, anchor=east] at (axis cs:72000000,2249) {Lc0 512$\times$15};
\node[font=\scriptsize, gray!85!black, anchor=east] at (axis cs:78000000,2312) {Lc0 T82 / BT3};
\node[font=\scriptsize, gray!85!black, anchor=east] at (axis cs:145000000,2385) {Lc0 BT4 (teacher)};
\node[font=\scriptsize, gray!85!black, anchor=north] at (axis cs:194388936,2115) {Lc0 T78};
\node[font=\scriptsize, gray!85!black, anchor=north] at (axis cs:270000000,2276) {Ruoss 270\,M};
\end{axis}
\end{tikzpicture}
\caption{Bot-scale round-robin Elo against stored weights from Table~\ref{tab:others} (Lc0~T82 pinned at 2,292).}
\label{fig:main}
\end{figure}
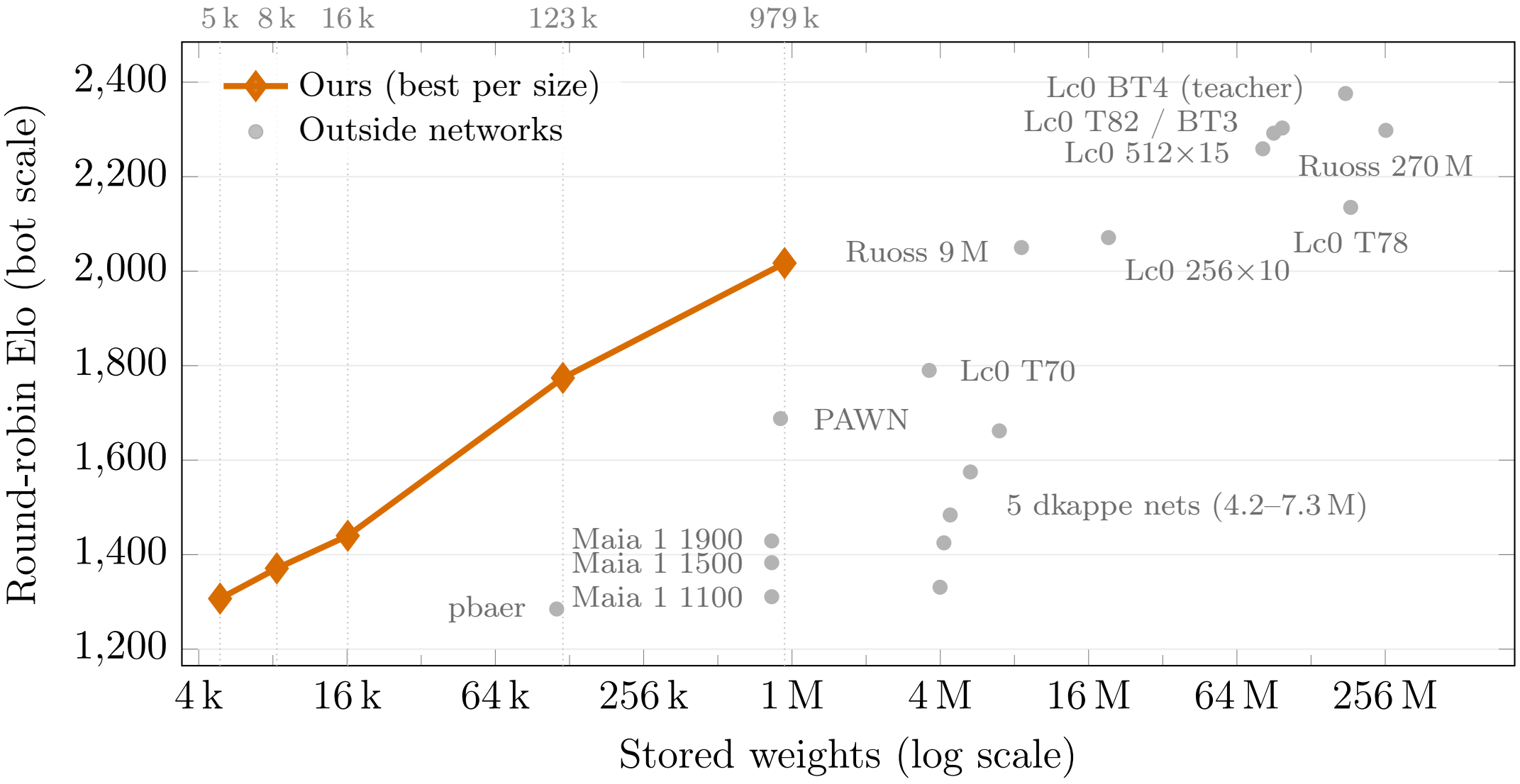
\begin{table}[htbp]
\centering
\caption{Round-robin Elo across 431,200~games and puzzle accuracy on 9,993~puzzles (ours bold).}
\label{tab:others}
\vspace{4pt}
\small
\begin{tabular}{@{}llrrr@{}}
\toprule
Network & Kind & Weights & Bot Elo & Puzzles \\
\midrule
Lc0 BT4 & teacher & 185,256,238 & 2,376 & 93.5\% \\
Lc0 BT3 & policy & 102,560,950 & 2,303 & 91.4\% \\
Ruoss et al.\ 270\,M & action value & 270\,M & 2,298 & 94.3\% \\
Lc0 T82 & policy (anchor) & 94,638,510 & 2,292 & 88.2\% \\
Lc0 512$\times$15 & distilled & 85,446,958 & 2,259 & 91.1\% \\
Lc0 T78 & policy & 194,388,936 & 2,135 & 81.3\% \\
Lc0 256$\times$10 & distilled & 20,204,372 & 2,071 & 78.2\% \\
Ruoss et al.\ 9\,M & action value & 8,954,240 & 2,050 & 86.2\% \\
\textbf{Ours 979\kw} & \textbf{looped pruned} $\mathbf{\times 24}$ & \textbf{978,570} & \textbf{2,017} & \textbf{83.9\%} \\
Lc0 T70 703810 & policy & 3,781,896 & 1,790 & 58.6\% \\
\textbf{Ours 123\kw} & \textbf{looped pruned} $\mathbf{\times 16}$ & \textbf{123,204} & \textbf{1,774} & \textbf{71.0\%} \\
PAWN (plain) & Stockfish moves & 942,057 & 1,688 & 74.6\% \\
dkappe 128$\times$10 & distilled & 7,284,299 & 1,662 & 57.8\% \\
dkappe 96$\times$8 & distilled & 5,558,187 & 1,575 & 51.6\% \\
dkappe 64$\times$6 & distilled & 4,600,619 & 1,484 & 47.0\% \\
\textbf{Ours 16\kw} & \textbf{looped pruned} $\mathbf{\times 4}$ & \textbf{16,498} & \textbf{1,440} & \textbf{49.8\%} \\
Maia~1 1900 & human moves & 867,437 & 1,429 & 46.9\% \\
dkappe 48$\times$5 & distilled & 4,338,039 & 1,425 & 41.7\% \\
Maia~1 1500 & human moves & 867,437 & 1,383 & 49.2\% \\
\textbf{Ours 8\kw} & \textbf{looped pruned} $\mathbf{\times 4}$ & \textbf{8,499} & \textbf{1,371} & \textbf{44.8\%} \\
dkappe 32$\times$4 & distilled & 4,184,299 & 1,331 & 33.7\% \\
Maia~1 1100 & human moves & 867,437 & 1,311 & 47.2\% \\
\textbf{Ours 5\kw} & \textbf{looped pruned} $\mathbf{\times 4}$ & \textbf{5,000} & \textbf{1,307} & \textbf{42.6\%} \\
pbaer & distilled & 116,234 & 1,285 & 36.5\% \\
\bottomrule
\end{tabular}

\vspace{2pt}
{\footnotesize All five bold rows are our marked looped pruned networks.}
\end{table}

\subsection{Direct Maia matchups}
\label{sec:maia}

In direct matches against Maia opponents trained to imitate human play~\cite{mcilroy2020maia,csslab2026maia3} (Table~\ref{tab:maia}), our 8\kw{} network scores 53.5\% ($\pm 5.5\%$) against Maia~1~1100 (around 1,369 Lichess blitz) and 49.5\% ($\pm 5.6\%$) against Maia~1~1500 (around 1,484 Lichess blitz).
At 16\kw{}, we score 52.5\% ($\pm 5.5\%$) against Maia~1~1900 (around 1,651 Lichess blitz) and 53.0\% ($\pm 6.1\%$) against Maia~3~1600 (around 1,798 Lichess blitz).
At 123\kw{} and 979\kw{}, our networks beat all nine Maia opponents.

\paragraph{Human-move agreement.} On 2,000 rated Lichess club games (1300 to 1600, median 1,467; one position per game, plies 10 to 80), our released 8\kw{} and 16\kw{} networks agree with the human move much more often than strength-limited Stockfish at similar ladder strength (40,000~nodes).
Against Stockfish~1320, 8\kw{} agrees 42.25\% vs.\ 26.05\%; against Stockfish~1500, 16\kw{} agrees 43.25\% vs.\ 28.25\% ($+16.2$ and $+15.0$ points, both 95\% paired-bootstrap CIs above $+12.6$ points).
Scored by 100,000-node Stockfish, both networks also have lower mean centipawn loss (48.6 vs.\ 62.7 at 8\kw{}; 40.5 vs.\ 58.7 at 16\kw{}) and fewer 200-cp blunders (1.95 and 2.65 points lower, both 95\% CIs below zero).
Maia models trained directly on human play still match club moves better: taking their top move, Maia~1 (1100 to 1900) hits 50.80\% to 52.95\% and Maia~3~1600 hits 56.40\%.

\begin{table}[htbp]
\centering
\caption{Score percentages and 95\% intervals over 200~games against nine Maia opponents.}
\label{tab:maia}
\vspace{4pt}
\scriptsize
\setlength{\tabcolsep}{2.6pt}
\renewcommand{\arraystretch}{1.12}
\begin{tabular}{@{}l r r r r r r r@{}}
\toprule
& Lichess & 5\kw{} & 8\kw{} & 16\kw{} & 123\kw{} & 979\kw{} dense & 979\kw{} pruned \\
Opponent & blitz & (5,000\,w) & (8,499\,w) & (16,498\,w) & (123,204\,w) & (468\kw{}, 981,572\,w) & (978,570\,w) \\
\midrule
\multicolumn{8}{@{}l}{\emph{Group A: Local policies with live Lichess accounts}} \\
Maia~1 1100 & $1{,}369 \pm 11$  & $43.3 \pm 6.1$ & $53.5 \pm 5.5$ & $69.8 \pm 5.1$ & $98.0 \pm 1.5$ & $97.8 \pm 1.6$ & $99.8 \pm 0.4$ \\
Maia~1 1500 & $1{,}484 \pm 14$  & $34.8 \pm 5.8$ & $49.5 \pm 5.6$ & $64.5 \pm 5.6$ & $94.3 \pm 2.6$ & $95.8 \pm 2.1$ & $99.0 \pm 1.3$ \\
Maia~1 1900 & $1{,}651 \pm 17$  & $27.3 \pm 4.5$ & $41.3 \pm 5.1$ & $52.5 \pm 5.5$ & $92.5 \pm 2.6$ & $92.3 \pm 2.9$ & $98.0 \pm 1.6$ \\
Maia~3 1600 & $1{,}798 \pm 72$  & $24.3 \pm 5.0$ & $44.0 \pm 5.6$ & $53.0 \pm 6.1$ & $95.8 \pm 2.4$ & $95.5 \pm 2.4$ & $98.8 \pm 1.3$ \\
Maia~3 1800 & $1{,}921 \pm 120$ & $18.3 \pm 5.1$ & $27.0 \pm 5.5$ & $44.0 \pm 6.0$ & $92.3 \pm 3.1$ & $92.5 \pm 3.1$ & $99.3 \pm 0.9$ \\
Maia~3 2000 & $1{,}976 \pm 106$ & $13.8 \pm 4.4$ & $17.8 \pm 4.8$ & $34.3 \pm 5.9$ & $88.5 \pm 4.0$ & $92.8 \pm 3.0$ & $97.8 \pm 1.6$ \\
\midrule
\multicolumn{8}{@{}l}{\emph{Group B: Higher-conditioning Maia~3 models (no human-rating estimate made)}} \\
Maia~3 2200 & --- & $10.0 \pm 3.4$ & $12.5 \pm 3.8$ & $18.0 \pm 4.5$ & $82.3 \pm 4.1$ & $84.8 \pm 4.1$ & $98.5 \pm 1.4$ \\
Maia~3 2400 & --- & $3.5 \pm 2.0$  & $6.0 \pm 3.3$  & $11.0 \pm 3.4$ & $74.0 \pm 5.9$ & $80.8 \pm 3.9$ & $94.8 \pm 2.6$ \\
Maia~3 2600 & --- & $6.0 \pm 2.6$  & $7.5 \pm 2.9$  & $15.8 \pm 4.6$ & $63.5 \pm 5.9$ & $73.8 \pm 5.0$ & $90.5 \pm 3.4$ \\
\bottomrule
\end{tabular}
\end{table}

\FloatBarrier
\section{What did not help}
\label{sec:nothelp}

Table~\ref{tab:negative} in Appendix~\ref{app:negative} lists 36 experiments that we left out.
None of the extra attention biases, alternative block designs, or other rule planes made it into our final setup.
Adding a value head or upweighting sharp positions hurt playing strength, self-play RL either lost or stayed neutral, and pruning parents worked best at $5\times$ or smaller.

\section{Related work, limitations, and conclusion}

\subsection{Related work}

\paragraph{Chess without explicit search.} Ruoss et al.~\cite{ruoss2024grandmaster} trained three networks of 9\,M, 136\,M, and 270\,M parameters on Stockfish action values.
Lc0~\cite{monroe2024mastering,csslab2026maia3} also has networks with weights ranging from tens of millions to hundreds of millions, and its BT4 network was used as our teacher.
Maia~\cite{mcilroy2020maia} has 867\kw{}-parameter networks (counted from the released weights) trained to mimic Lichess human play, and Maia~3~\cite{csslab2026maia3} is a 79\,M rating-conditioned model.
The concurrent PAWN project~\cite{d3xvn-pawn} trained a 942\kw{} network on Lichess evaluation positions with Stockfish targets, closest in size to our 979\kw{} model.
Open repositories also contain smaller models such as pbaer's 116\kw{} square transformer~\cite{pbaer-neural-chess}, five dkappe 11258-series distilled Lc0 convolutional nets (4.2\,M to 7.3\,M)~\cite{dkappe-leela-weights}, and Lc0's 3.8\,M T70.
As prior rating scales were not compatible, most of them were evaluated in a round robin.

\paragraph{Small networks with search.} Inside searching engines, NNUE~\cite{nasu2018nnue} is evaluated millions of times at the leaf nodes of an alpha-beta search.
We do not run any explicit search, and only do one forward pass of the policy per move.

\paragraph{Distillation, pruning, and weight reuse.} Our networks are trained using policy distillation from a larger teacher~\cite{hinton2015distilling}, gradual magnitude pruning with RigL regrowth~\cite{zhu2017prune,evci2020rigging} (motivated by work on sparse trainable subnetworks~\cite{frankle2019lottery}), and one shared transformer block run repeatedly as in Universal Transformers~\cite{dehghani2019universal} and ALBERT~\cite{lan2020albert}.
Recently, looped transformers with input reinjection were found to match unlooped models on in-context learning with under 10\% of the parameters~\cite{yang2024looped}.
On combinatorial puzzles, HRM~\cite{wang2025hrm} and Tiny Recursive Model~\cite{jolicoeur2025trm} are small recursive networks using iterative latent refinement without chain-of-thought.
On chess, Schwarzschild et al.~\cite{schwarzschild2021learn} used weight-shared recurrent blocks on chess puzzles and beat unshared networks, while our networks play full games without explicit search.

\subsection{Limitations}

\paragraph{Single training seed.} Most of the networks presented in this paper are trained with a single seed.
We observed a spread of 6.9 to 9.0~Elo across training seeds for earlier plain dense runs at 123\kw{}, 8.9~Elo across two marked 16\kw{} training seeds (1,473.1 vs.\ 1,482.0 pooled 4-level Stockfish Elo, same marks seed), and 10.0~Elo across two marked 8\kw{} training seeds (1,383.8 vs.\ 1,373.8, both stages reseeded).
The three spreads observed are within our 17-Elo difference bar (there are two or three trainings per size).
At 979\kw{}, we directly transferred the $5.18\times$ pruning parent ratio without screening any parents, which we leave for future work.

\paragraph{Evaluation scope.} Our primary scale uses Stockfish~16 on a fixed setting, and our cross-engine ratings are from a deterministic bot-vs-bot round-robin.
We chose not to run a live bot account on Lichess due to low visibility and the networks demanding a large enough sample size of people for the resulting Elo to be accurate.
Instead, we play controlled direct head-to-head matches with the nine local Maia opponents (three Maia~1 networks and six Maia~3 settings), as they closely resemble human play.

\paragraph{Storage vs.\ inference tradeoff.} Network size is measured by nonzero stored weights, rather than runtime compute or disk size.
Looping and pruning exchange additional compute for fewer stored parameters.
At 8,499 stored weights, the raw fp16 values take up 16,998~bytes, while lossless-to-fp16 \texttt{CS16 zstd -19} uses 19,413~bytes, and adding an illustrative 1-bit mask over the 31,230~slots to the raw fp16 values gives 20,902~bytes before headers.
Playing strength is always measured in fp32, not fp16.
Appendix~\ref{app:specs} (Table~\ref{tab:specs}) lists the full architectures, per-move multiply-adds, and compressed byte sizes.

\paragraph{No move history.} Aside from the 50-move counter, a repetition flag, and two repetition planes, we do not provide move history in our network inputs.
When there are multiple repeating moves at once, the network cannot tell which exact move causes the repetition from just the two from/to planes.
The network also cannot see multi-ply repetition cycles, which can cause avoidable threefold-repetition draws.

\subsection{Conclusion}

Previous top searchless networks had weights in the tens to hundreds of millions.
For this reason, a network appeared to need a certain size to play competently without search.
We show that this is not the case, because a single-pass network plays toe-to-toe with Stockfish's lowest setting (1320) at 8,499 stored weights and wins decisively at 16,498 weights, orders of magnitude smaller.
Reinforcement learning through self-play, on the other hand, did not help our 123\kw{} model, and none of the other transformer block variants made it into the final setup.
Compressing sparse looped weights down to a minimal disk size with low latency and adding lightweight move history without search remain open.

\section*{Release}

Code, training configurations for the released networks and selected baselines, final model weights, and a browser demo are released under the Apache-2.0 license at \url{https://github.com/AkritW/tiny-chess-networks}, \url{https://huggingface.co/akritw/tiny-chess-networks}, and \url{https://chess.akritw.com}.
Released weights cover the four playable sizes from 8\kw{} to 979\kw{}; 5\kw{} is included as a training configuration only.
The Lc0 engine code is under GPL-3.0 and its training data is released under the ODbL/DbCL license, while the BT4 teacher weights are not explicitly licensed.

{\small
\bibliographystyle{plain}
\bibliography{refs}
}
\clearpage
\appendix
\section{Architectures, encoding, and compute}
\label{app:specs}

Table~\ref{tab:encoding} lists the input planes and scalars, and Table~\ref{tab:specs} lists full model dimensions, per-move multiply-adds, and compressed sizes.
Pruning and looping use more inference compute to store fewer parameters by reusing weights or setting them to zero.
Even with extra compute included, our looped and pruned networks use less compute than Ruoss et al.'s~\cite{ruoss2024grandmaster} action-value transformers as they perform a separate forward pass per legal move, about 30~passes per position (29.4 legal moves per position in their Table~A1).
Our 24-loop pruned 979\kw{} network uses $2.7\times$ fewer matrix multiply-adds per move than Ruoss et al.'s 9\,M network without sparse acceleration ($13.0\times$ fewer when only nonzero weights are counted), and our 24-loop dense 979\kw{} model uses $14.8\times$ fewer.

\begin{table}[htbp]
\centering
\caption{Input channels per square from the side to move, totaling 20~base, 35~unmarked, and 37~marked channels.}
\label{tab:encoding}
\vspace{4pt}
\small
\setlength{\tabcolsep}{5pt}
\begin{tabular}{@{}llrl@{}}
\toprule
Group & Kind & Ch. & Definition and scaling \\
\midrule
\multicolumn{4}{@{}l}{\emph{Base representation (14 planes + 6 scalars = 20 channels)}} \\
Pieces (ours / opp.) & Planes & 12 & Binary occupancy for P, N, B, R, Q, K (ours first) \\
En passant & Plane & 1 & 1 on rank 8 in pushed pawn's file if pseudo-legal EP exists \\
Board bias & Plane & 1 & All-ones constant plane \\
Castling rights & Scalars & 4 & Binary flags (us K/Q, opponent K/Q) \\
Repetition flag & Scalar & 1 & 1 if current position occurred earlier in the game, else 0 \\
Fifty-move clock & Scalar & 1 & Halfmove counter divided by 100 \\
\midrule
\multicolumn{4}{@{}l}{\emph{Rule-computed groups (+9 planes + 6 scalars $\to$ 35 channels, unmarked base)}} \\
Attacks & Planes & 2 & Squares attacked by us / by opponent (binary) \\
Pins and check & Planes & 3 & Our pinned pieces, opponent's pinned pieces, pieces giving check \\
Move destinations & Planes & 2 & Our legal destinations; opponent's pseudo-legal destinations \\
Attacker counts & Planes & 2 & Attacker count per square (ours / opp.), $\min(n/4,\,1)$ \\
Material balance & Scalars & 6 & $(n_{\text{us}}-n_{\text{opp}})/[8,2,2,2,1]$ for P--Q; total $(1,3,3,5,9)/39$ \\
\midrule
\multicolumn{4}{@{}l}{\emph{Fine-tuned repetition marks (+2 planes $\to$ 37 channels)}} \\
Repetition marks & Planes & 2 & From/to max over legal moves: 0.5 seen once, 1.0 draws now \\
\bottomrule
\end{tabular}
\end{table}

\begin{table}[htbp]
\centering
\caption{Dimensions, weights, per-move multiply-adds, and \texttt{CS16 zstd -19} sizes for our networks and Ruoss et al.'s baselines.}
\label{tab:specs}
\vspace{4pt}
\footnotesize
\setlength{\tabcolsep}{2.2pt}
\begin{tabular}{@{}lrrrrrrr@{\hspace{8pt}}r@{}}
\toprule
 & & & & \multicolumn{2}{c}{Weights} & \multicolumn{2}{c}{MACs / move} & \multicolumn{1}{c}{Bytes} \\
\cmidrule(lr){5-6} \cmidrule(lr){7-8} \cmidrule(l){9-9}
Network & $d$ & $H$ & Depth & Parent & Stored & Dense & Nonzero & \texttt{zstd -19} \\
\midrule
5\kw{} dense$^{\mathparagraph}$ & 6 & 3 & $3 \times 1$ & -- & 4,971 & 0.41\,M & -- & 9,481 \\
5\kw{} looped dense$^*$ & 12 & 6 & $1 \times 4$ & -- & 4,982 & 0.94\,M & -- & 9,913 \\
5\kw{} looped pruned (regrowth) & 24 & 12 & $1 \times 4$ & 14,198 & 5,000 & 2.85\,M & 1.76\,M & 11,293 \\
\midrule
8\kw{} dense$^*$ & 12 & 4 & $3 \times 1$ & -- & 8,482 & 0.72\,M & -- & 16,611 \\
8\kw{} looped dense$^*$ & 16 & 8 & $1 \times 4$ & -- & 8,482 & 1.68\,M & -- & 16,530 \\
8\kw{} looped pruned (regrowth) & 40 & 20 & $1 \times 4$ & 31,230 & 8,499 & 6.62\,M & 3.08\,M & 19,413 \\
\midrule
16\kw{} dense$^{*\mathparagraph}$ & 18 & 6 & $3 \times 1$ & -- & 16,212 & 1.19\,M & -- & 30,001 \\
16\kw{} looped dense$^{*\S\mathparagraph}$ & 24 & 8 & $1 \times 4$ & -- & 16,428 & 3.44\,M & -- & 29,756 \\
16\kw{} looped pruned (pre-regrowth) & 50 & 25 & $1 \times 4$ & 46,553 & 16,498 & 9.77\,M & 3.76\,M & -- \\
16\kw{} looped pruned (regrowth) & 72 & 36 & $1 \times 4$ & 83,726 & 16,498 & 18.89\,M & 6.02\,M & 38,967 \\
\midrule
123\kw{} dense$^{\mathparagraph}$ & 32 & 8 & $8 \times 1$ & -- & 124,584 & 9.78\,M\rlap{$^\parallel$} & -- & 228,522 \\
123\kw{} looped dense$^*$ & 90 & 9 & $1 \times 16$ & -- & 123,111 & 116.1\,M\rlap{$^\dagger$} & -- & 228,042 \\
123\kw{} looped pruned (regrowth) & 216 & 12 & $1 \times 16$ & 609,152 & 123,204 & 603.2\,M\rlap{$^\dagger$} & 161.4\,M\rlap{$^\parallel$} & 280,989 \\
\midrule
979\kw{} dense$^{\mathparagraph\#}$ & 80 & 10 & $12 \times 1$ & -- & 981,572 & 71.4\,M\rlap{$^\parallel$} & -- & 1,806,007 \\
979\kw{} looped dense$^{\mathparagraph}$ & 270 & 54 & $1 \times 24$ & -- & 960,234 & 1.40\,G\rlap{$^\dagger$} & -- & 1,737,984 \\
979\kw{} looped pruned (regrowth) & 640 & 80 & $1 \times 24$ & 5,065,770 & 978,570 & 7.68\,G\rlap{$^\ddagger$} & 1.66\,G\rlap{$^\parallel$} & 2,236,581 \\
\midrule
Ruoss et al.\ 9\,M ($\approx$30 passes) & 256 & 8 & $8 \times 1$ & -- & 8,954,240 & 20.7\,G & -- & -- \\
Ruoss et al.\ 270\,M ($\approx$30 passes) & 1,024 & 8 & $16 \times 1$ & -- & 270\,M & 642.6\,G & -- & -- \\
\bottomrule
\end{tabular}

\vspace{3pt}
{\scriptsize
\begin{tabular}{@{}l@{\hspace{5pt}}>{\raggedright\arraybackslash}p{0.89\linewidth}@{}}
$*$ & Non-$4\times$ FFN width: 5\kw{} LD 30 ($2.5\times$), 8\kw{} D 21 ($1.75\times$), 8\kw{} LD 80 ($5\times$), 16\kw{} D 36 ($2\times$), 16\kw{} LD 144 ($6\times$), 123\kw{} LD 382 ($4.24\times$). \\
$\S$ & No loop momentum. \\
$\mathparagraph$ & Untrained value head included: 257 (5\kw{} D), 641 (16\kw{} D), 833 (16\kw{} LD), 2,177 (123\kw{} D), 5,249 (979\kw{} D), 17,409 (979\kw{} LD). \\
$\dagger/\ddagger$ & Matrix-only MACs; with rel.\ keys: 122.0\,M (123\kw{} LD), 617.3\,M (123\kw{} P), 1.43\,G (979\kw{} LD), $\ddagger$\,7.74\,G (979\kw{} P, marked 468\kw{} release). \\
$\parallel$ & Includes rel.\ keys; matrix-only: 8.73\,M (123\kw{} D), 147.3\,M nonzero (123\kw{} P), 67.5\,M (979\kw{} D), 1.59\,G nonzero (979\kw{} P). \\
$\#$ & Measured on the 468\kw{}-step checkpoint. \quad Ruoss et al.: 29.4 passes/move (Table~A1). \\
Raw & \texttt{fp16} + 1-bit mask (pruned): 11.8\,KB (5\kw{}), 20.9\,KB (8\kw{}), 43.5\,KB (16\kw{}), 322.6\,KB (123\kw{}), 2.59\,MB (979\kw{}). \\
Key & D = dense, LD = looped dense, P = looped pruned; \texttt{CS16} = our container (header + smaller of full/sparse fp16, lossless to fp16). \\
\end{tabular}}

\vspace{3pt}
{\footnotesize Nonzero MACs assume ideal zero-skipping, and no regrowth-pruned network has a value head. \texttt{CS16} stores either all fp16 weights or sparse fp16 weights with a packed 1-bit mask per tensor, compressed with zstd level~19. Playing strength is always measured in fp32.}
\end{table}

\FloatBarrier
\section{Loop-count screening and mechanics}
\label{app:loops}

We record 30,000-step screening losses across loop counts to pick the depth of each size from 8\kw{} up. We increase the loop count only when the loss drops by more than our 0.010 screening bar. The only exception is 979\kw{}, where we pick 24~loops (0.0051 loss improvement over 16~loops) as it matches our 24-loop dense baseline.

\begin{table}[htbp]
\centering
\caption{Held-out policy loss at 30,000~steps by loop count for plain looping on top and heavy-ball momentum on the bottom.}
\label{tab:loops}
\vspace{4pt}
\small
\setlength{\tabcolsep}{4.5pt}
\begin{tabular}{@{}lrrrrrrrr@{}}
\toprule
 & \multicolumn{8}{c}{Loop passes ($L$)} \\
\cmidrule(l){2-9}
Size (variant) & 1 & 2 & 4 & 8 & 12 & 16 & 24 & 32 \\
\midrule
15\kw{} (plain)  & --      & --      & 11.7158 & 11.7106 & --      & 11.7135 & --      & -- \\
123\kw{} (plain) & 11.6566 & 11.5293 & 11.4611 & 11.4290 & 11.4216 & 11.4144 & --      & -- \\
979\kw{} (plain) & --      & --      & --      & --      & 11.2330 & --      & 11.2206 & -- \\
\midrule
16\kw{} (momentum)  & -- & -- & \textbf{11.7032} & 11.6970 & -- & -- & -- & -- \\
123\kw{} (momentum) & -- & -- & -- & 11.4168 & -- & \textbf{11.3979} & -- & 11.3948 \\
979\kw{} (momentum) & -- & -- & -- & -- & -- & 11.2004 & \textbf{11.1953}$^*$ & 11.1922 \\
\bottomrule
\end{tabular}

\vspace{3pt}
{\scriptsize
\begin{tabular}{@{}l@{\hspace{5pt}}>{\raggedright\arraybackslash}p{0.89\linewidth}@{}}
$*$ & 979\kw{} 24 vs.\ 16~loops: $-0.0051$ (32~loops adds $-0.0031$). \\
Notes & 15\kw{} early screen; 979\kw{} momentum lr $8\times 10^{-3}$; pruned 8\kw{} $L=8$ vs.\ $L=4$: gained $0.0087$ ($<0.010$ keep bar). \\
\end{tabular}}

\vspace{2pt}
{\footnotesize Bold numbers mark the chosen loop count for each size, and stored weights vary by less than 2\% per row. At 979\kw{}, 24~loops is kept to match the plain 24-loop baseline.}
\end{table}

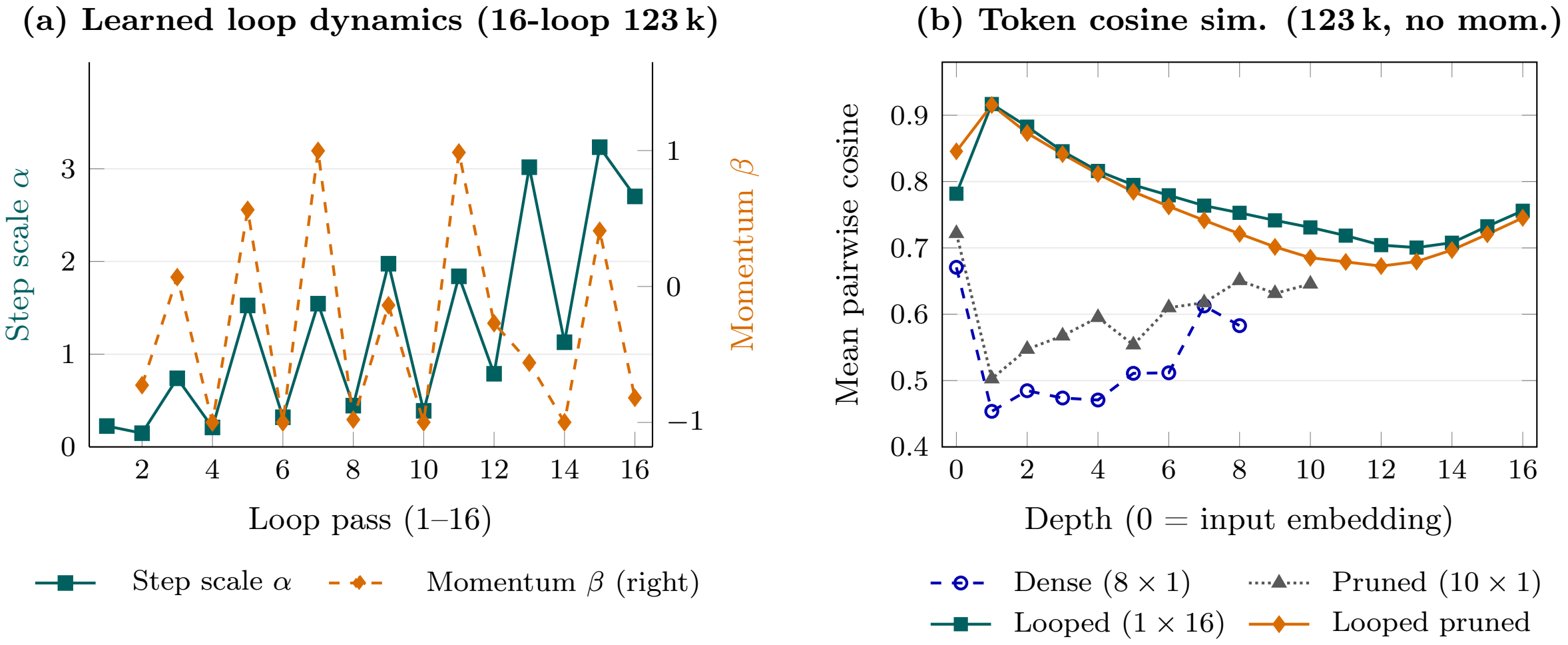
\begin{figure}[htbp]
\centering
\begin{minipage}[t]{0.49\textwidth}
\vspace{0pt}
\centering
\begin{tikzpicture}
\begin{axis}[
  width=0.92\textwidth, height=5.4cm,
  title style={font=\footnotesize\bfseries, yshift=-3pt},
  title={(a) Learned loop dynamics (16-loop 123\kw)},
  xlabel={Loop pass (1--16)},
  ylabel={Step scale $\alpha$},
  ylabel style={teal!75!black},
  xmin=0.5, xmax=16.5,
  ymin=0, ymax=4.15,
  xtick={2,4,6,8,10,12,14,16},
  ytick={0,1,2,3},
  axis y line*=left,
  axis x line*=bottom,
  ymajorgrids=true,
  grid style={gray!15},
  tick label style={font=\scriptsize},
  label style={font=\footnotesize},
  legend style={at={(0.5,-0.28)}, anchor=north, legend columns=2, column sep=8pt,
    font=\scriptsize, draw=none, fill=none},
  legend cell align=left,
]
\addplot[teal!75!black, thick, mark=square*, mark size=1.8pt] coordinates {
  (1,0.225) (2,0.148) (3,0.740) (4,0.210) (5,1.526) (6,0.320)
  (7,1.545) (8,0.445) (9,1.976) (10,0.389) (11,1.840) (12,0.789)
  (13,3.017) (14,1.129) (15,3.233) (16,2.702)};
\label{plot:alpha}
\addlegendentry{Step scale $\alpha$}
\addlegendimage{orange!85!black, thick, dashed, mark=diamond*, mark size=2pt}
\addlegendentry{Momentum $\beta$ (right)}
\end{axis}
\begin{axis}[
  width=0.92\textwidth, height=5.4cm,
  xmin=0.5, xmax=16.5,
  ymin=-1.18, ymax=1.65,
  ytick={-1,0,1},
  ylabel={Momentum $\beta$},
  ylabel style={orange!85!black},
  axis y line*=right,
  axis x line=none,
  tick label style={font=\scriptsize},
  label style={font=\footnotesize},
]
\addplot[orange!85!black, thick, dashed, mark=diamond*, mark size=2pt,
  mark options={solid}] coordinates {
  (2,-0.726) (3,0.069) (4,-1.000) (5,0.564) (6,-1.000) (7,0.998)
  (8,-0.979) (9,-0.138) (10,-0.999) (11,0.986) (12,-0.270) (13,-0.561)
  (14,-0.999) (15,0.410) (16,-0.819)};
\end{axis}
\end{tikzpicture}
\end{minipage}\hfill
\begin{minipage}[t]{0.49\textwidth}
\vspace{0pt}
\centering
\begin{tikzpicture}
\begin{axis}[
  width=0.96\textwidth, height=5.4cm,
  title style={font=\footnotesize\bfseries, yshift=-3pt},
  title={(b) Token cosine sim. (123\kw{}, no mom.)},
  xlabel={Depth (0 = input embedding)},
  ylabel={Mean pairwise cosine},
  xmin=-0.4, xmax=16.4,
  ymin=0.40, ymax=0.98,
  xtick={0,2,4,6,8,10,12,14,16},
  ytick={0.4,0.5,0.6,0.7,0.8,0.9},
  ymajorgrids=true,
  grid style={gray!15},
  tick label style={font=\scriptsize},
  label style={font=\footnotesize},
  legend style={at={(0.5,-0.28)}, anchor=north, legend columns=2, column sep=4pt,
    font=\scriptsize, draw=none, fill=none},
  legend cell align=left,
]
\addplot[blue!70!black, thick, dashed, mark=o, mark size=1.7pt, mark options={solid, fill=white}] coordinates {
  (0,0.6707) (1,0.4536) (2,0.4847) (3,0.4737) (4,0.4707)
  (5,0.5109) (6,0.5117) (7,0.6125) (8,0.5828)};
\addlegendentry{Dense ($8\times 1$)}

\addplot[gray!70!black, thick, densely dotted, mark=triangle*, mark size=1.8pt, mark options={solid}] coordinates {
  (0,0.7218) (1,0.5027) (2,0.5473) (3,0.5674) (4,0.5952)
  (5,0.5539) (6,0.6099) (7,0.6174) (8,0.6509) (9,0.6314) (10,0.6456)};
\addlegendentry{Pruned ($10\times 1$)}

\addplot[teal!75!black, thick, mark=square*, mark size=1.6pt] coordinates {
  (0,0.7817) (1,0.9169) (2,0.8828) (3,0.8457) (4,0.8160)
  (5,0.7949) (6,0.7793) (7,0.7637) (8,0.7529) (9,0.7415)
  (10,0.7309) (11,0.7185) (12,0.7042) (13,0.7005) (14,0.7078)
  (15,0.7325) (16,0.7560)};
\addlegendentry{Looped ($1\times 16$)}

\addplot[orange!85!black, thick, mark=diamond*, mark size=1.9pt] coordinates {
  (0,0.8456) (1,0.9154) (2,0.8731) (3,0.8414) (4,0.8115)
  (5,0.7846) (6,0.7626) (7,0.7416) (8,0.7212) (9,0.7015)
  (10,0.6852) (11,0.6789) (12,0.6726) (13,0.6794) (14,0.6968)
  (15,0.7205) (16,0.7453)};
\addlegendentry{Looped pruned}
\end{axis}
\end{tikzpicture}
\end{minipage}
\caption{Loop checks at 123\kw{}. Left: step scale and momentum in a 30,000-step screening run. Right: token cosine similarity in earlier full-length runs without momentum.}
\label{fig:loop-mech}
\end{figure}

\FloatBarrier
\section{Additional evaluation breakdowns}
\label{app:eval}

Three higher Stockfish levels (2100, 2300, and 2500) are added as extra evaluation for our 979\kw{} network as our previous four primary levels of Stockfish (1320--1900) are already saturated.
From these extra levels, we observe that our 979\kw{} pruned network fits higher than its 4-level pooled Elo, with 2,513.4 on the upper three levels (58.2\% against Stockfish~2500) and 2,475.9 across all seven, vs.\ 2,264.2.

Head-to-head match scores against outside engines and matched 468\kw{}-step ablations appear in Table~\ref{tab:h2h}, and the five evaluation checks appear in Table~\ref{tab:audits}.

\begin{table}[htbp]
\centering
\caption{Match scores from 200-game round-robin pairs (top) and 400-game 468\kw{}-step internal checks (bottom).}
\label{tab:h2h}
\vspace{4pt}
\footnotesize
\setlength{\tabcolsep}{3.0pt}
\begin{tabular}{@{}llrrr@{}}
\toprule
Model A & Model B (Opponent) & B weights & W/D/L & Score ($\Delta$Elo, 95\% CI) \\
\midrule
\multicolumn{5}{@{}l}{\emph{Outside networks (200 games, round-robin ECO openings)}} \\
979\kw{} looped pruned $\times 24$ & Lc0 256$\times$10     & 20,204,372 & 52/67/81   & 42.8\% \\
                                   & Ruoss et al.\ 9\,M    & 8,954,240  & 41/84/75   & 41.5\% \\
                                   & Lc0 T70 703810        & 3,781,896  & 130/54/16  & 78.5\% \\
                                   & dkappe 128$\times$10  & 7,284,299  & 168/26/6   & 90.5\% \\
                                   & PAWN (plain)          & 942,057    & 169/26/5   & 91.0\% \\
\midrule
123\kw{} looped pruned $\times 16$ & Lc0 T70 703810        & 3,781,896  & 55/60/85   & 42.5\% \\
                                   & PAWN (plain)          & 942,057    & 92/66/42   & 62.5\% \\
                                   & dkappe 128$\times$10  & 7,284,299  & 92/65/43   & 62.3\% \\
\midrule
16\kw{} looped pruned $\times 4^*$ & Maia~1 1500           & 867,437    & 88/64/48   & 60.0\% \\
                                   & dkappe 48$\times$5    & 4,338,039  & 57/99/44   & 53.3\% \\
                                   & dkappe 32$\times$4    & 4,184,299  & 97/80/23   & 68.5\% \\
                                   & pbaer                 & 116,234    & 120/38/42  & 69.5\% \\
\midrule
8\kw{} looped pruned $\times 4^\dagger$ & dkappe 32$\times$4 & 4,184,299 & 69/98/33  & 59.0\% \\
                                        & pbaer               & 116,234   & 94/44/62  & 58.0\% \\
                                        & dkappe 48$\times$5 & 4,338,039 & 32/103/65 & 41.8\% \\
\midrule
5\kw{} looped pruned $\times 4$    & dkappe 32$\times$4    & 4,184,299  & 56/100/44  & 53.0\% \\
                                   & Maia~1 1100           & 867,437    & 59/73/68   & 47.8\% \\
\midrule
\multicolumn{5}{@{}l}{\emph{Matched 468\kw{}-step internal ablations (400 games, 200 ECO openings)}} \\
979\kw{} pruned (unmarked) & 979\kw{} looped dense & 960,234 & 117/211/72 & 55.6\% ($+39.3$, [$+17.4, +61.4$]) \\
979\kw{} looped dense      & 979\kw{} plain dense (468\kw{}) & 981,572 & 173/171/56 & 64.6\% ($+104.7$, [$+79.5, +130.0$]) \\
979\kw{} pruned (unmarked) & 979\kw{} plain dense (468\kw{}) & 981,572 & 188/179/33 & 69.4\% ($+142.1$, [$+117.2, +168.4$]) \\
979\kw{} pruned (marked)   & 979\kw{} looped dense & 960,234 & 165/160/75 & 61.3\% ($+79.5$, [$+56.1, +103.7$]) \\
979\kw{} pruned (marked)   & 979\kw{} plain dense (468\kw{}) & 981,572 & 232/130/38 & 74.3\% ($+184.0$, [$+157.7, +211.1$]) \\
123\kw{} pruned (unmarked) & 123\kw{} looped dense & 123,111 & 145/205/50 & 61.9\% ($+84.1$, [$+60.5, +108.5$]) \\
123\kw{} pruned (marked)   & 123\kw{} looped dense & 123,111 & 201/150/49 & 69.0\% ($+139.0$, [$+113.3, +165.2$]) \\
\bottomrule
\end{tabular}

\vspace{3pt}
{\scriptsize
\begin{tabular}{@{}l@{\hspace{5pt}}>{\raggedright\arraybackslash}p{0.89\linewidth}@{}}
$*$ & Marked regrowth-pruned 16\kw{} (16,498w): 49.0\% deterministic ECO vs.\ Maia~1 1900 (52.5\% sampled in Table~\ref{tab:maia}). \\
$\dagger$ & Marked 8\kw{} (8,499w): 95\% CIs $\pm 4.5$--$5.9$~pp. \\
\end{tabular}}

\vspace{2pt}
{\footnotesize All five top rows are our marked looped pruned networks. Games ran without a length cap, and 95\% paired-bootstrap intervals use 10,000 draws.}
\end{table}

\begin{table}[htbp]
\centering
\caption{Five evaluation checks and sampling settings used in our experiments.}
\label{tab:audits}
\vspace{4pt}
\footnotesize
\setlength{\tabcolsep}{4pt}
\begin{tabular}{@{}l@{\hspace{5pt}}>{\raggedright\arraybackslash}p{0.29\linewidth}@{\hspace{5pt}}>{\raggedright\arraybackslash}p{0.46\linewidth}@{}}
\toprule
Audit & Scope / setting & Result / exact values \\
\midrule
Opening overlap & 250 2-ply starts/seed (with replacement) & Seeds 4--6 share 636/750 starts (286/336 distinct) with seeds 1--3. \\
 & Two 979\kw{} controls, seeds 4--6 minus 1--3 & $-13.0$, $-2.4$~Elo (4-level); $-9.0$, $+9.0$~Elo (7-level). \\
 & Table~\ref{tab:main} seeds & Seeds 1--3: plain dense 5\kw{}/16\kw{}/123\kw{}/979\kw{}, looped dense 16\kw{}; rest: seeds 4--6. \\
\midrule
Held-out overlap & 49,943 scored vs.\ 104\,M pool & 28 (0.056\%) exact; 233 (0.47\%) color mirrors or near-twins. \\
 & Drop 28 exact matches & 16\kw{} seed selection unchanged ($-0.0061$~CE). \\
\midrule
\begin{tabular}[t]{@{}l@{}}Repetition-marks\\pilot\end{tabular} & 15\kw{} steps, lr $2\times 10^{-3}$, 500 warmup, cosine & Re-pruned every 500 steps over 500--6,000 (no regrowth). \\
 & 15/85 mix (rated Lichess 1400--2200, $\ge$180\,s, 8-ply BT4 + base) & 16\kw{} pilot: 54.0\% [49.5, 58.5] vs.\ flag-only; 52.75\% [47.5, 57.75] vs.\ unmarked. \\
\midrule
GPU parity & Strict fp32 (\texttt{allow\_tf32=False}) vs.\ CPU & 500/500 argmax match at 16\kw{} and 979\kw{} (max logit diff $\le 1.47\times 10^{-5}$). \\
\midrule
Maia sampling & Maia~1 1100 / 1500 / 1900 & Argmax; 19\% ($T=0.47$) / 18\% ($T=0.53$) sampled per game + argmax. \\
 & Maia~3 79\,M (with history) & $T=1.0$, top-$p=0.95$. \\
 & Table~\ref{tab:maia} match format & 200 color-paired games/cell, 100 fixed 2-ply openings, 95\% paired-bootstrap CIs. \\
 & Table~\ref{tab:maia} blitz (human-only, 14~Dec.\ 2026) & $\pm$ opp.-clustered SE: 2,118 / 1,803 / 2,078 games (Maia~1); 735 / 171 / 80 (Maia~3 1600--2000). \\
\midrule
Table~\ref{tab:recipe} notes & Single training seed, 6,000 games/rung (3 seeds), width adjusted ($\le$16,498w) & Plain dense 16,475w (no value head, vs.\ Table~\ref{tab:main}'s 16,212); looped dense uses momentum (vs.\ Table~\ref{tab:main}'s no-momentum row); Muon $+16.2$~Elo, 95\% CI $[-3.4, +36.8]$. \\
\midrule
Table~\ref{tab:others} notes & 67-player raw-argmax BayesElo (Lc0~T82 $=2{,}292$) & Omits 38 internal checkpoints + 5 outside bots (live-bot anchors BT4-1740 2,341, Leela1Node 83\,M 2,040, Lc0-9149 4.6\,M 1,458, Princhess-policy 1,416, and filter-assisted PAWN 1,742). \\
 & Puzzles \& BT4 count & All re-measured (Ruoss pub.: 88.9\% / 95.4\% / 88.6\% for 9\,M / 270\,M / T82); BT4 191.3\,M total (185.3\,M in ONNX export). \\
\bottomrule
\end{tabular}
\end{table}

\clearpage
\section{Full screening and negative-results catalog}
\label{app:negative}

Table~\ref{tab:negative} collects the individual screening and full-length experiments
summarized in Section~\ref{sec:nothelp}.

\begin{table}[htbp]
\centering
\caption{Catalog of 36~experiments not used in the final setup.}
\label{tab:negative}
\vspace{4pt}
\scriptsize
\setlength{\tabcolsep}{2pt}
\renewcommand{\arraystretch}{1.06}
\begin{tabular}{@{}l@{\hspace{4pt}}l@{\hspace{4pt}}r@{\hspace{7pt}}l@{}}
\toprule
Idea tested & Scale / setting & Measured delta & Outcome \\
\midrule
\multicolumn{4}{@{}l}{\emph{Distillation targets and losses}} \\
Add value head & 123\kw{} dense, full & $-30.5$ Elo & Worse \\
Teacher temp.\ $T=1$ / $T=3$ & 123\kw{} dense (old) & $-24$ / $-44$ Elo & Worse vs.\ $T=2$ \\
Teacher temp.\ $T=1.5$ / $T=2.5$ & 123\kw{} L16, 30\kw{} st. & $-0.14$ / $-0.28$ pp top-1 & Flat / worse \\
Sharp-pos.\ weight ($3\times$) & 123\kw{} L16 mom., 30\kw{} st. & $+2.1$ pp puz., $-36.7$ Elo & Hurts games \\
Mix SF best move (20\%) & 123\kw{} dense, full & $+1.9$ Elo & Inside noise \\
Stage-2 depth-12 SF fine-tune & 123\kw{} dense (old) & $-7$ to $-39$ Elo & Worse \\
Short look-ahead targets & 123\kw{} dense, full / stage 2 & $-5.2$ to $-50.6$ Elo & Hurts games \\
123\kw{} teacher assistant (50/50) & 16\kw{} L4, 30\kw{} st. & $-0.0038$ CE, $-0.29$ pp deep & Decayed $4\times$ \\
Train-only WDL+MLH heads & 123\kw{} L16 mom., 30\kw{} st. & $+0.0033$ CE, $-0.28$ pp top-1 & Always worse \\
Skewed KL ($\alpha=0.1$) & 123\kw{} dense, 30\kw{} st. & $+0.0013$ CE & Worse \\
Rev.\ skewed KL / JSD & 123\kw{} L16, 10\kw{} st. & $+0.0205$ / $+0.0102$ CE & Clearly worse \\
Z-score logit standardization & 123\kw{} L16, 30\kw{} st. & $-0.53$ pp top-1 & Worse (tied dense) \\
\midrule
\multicolumn{4}{@{}l}{\emph{Post-training}} \\
On-policy own-game distill. & 123\kw{} dense / pruned & $+2.5$ / $-16.8$, $-0.8$ Elo & Noise / worse \\
KL-RL: PPO/GRPO/CISPO & 123\kw{} pruned, 100 iter. & $-40.8$/$-89.8$/$-258.1$; $-9.8$ & Lose; gentle flat \\
\midrule
\multicolumn{4}{@{}l}{\emph{Extra inputs and attention biases}} \\
Smolgen (equal weights) & 979\kw{} dense, 30\kw{} st. & $-0.0004$ CE & Below 0.005 bar \\
Attack-graph attention bias & 123\kw{} dense, 30\kw{} st. & $-0.0027$ CE & Below 0.005 bar \\
Attack-graph (49\kw{}$\to$19\kw{} pruned) & 49\kw{} 30\kw{} / 19\kw{} full & $-0.0062$ CE; $+2.0$ Elo & Inside noise \\
Geometric attention bias & 123\kw{} L16, 30\kw{} st. & $-0.0045$ CE & Below 0.010 bar \\
Relative keys below 123\kw{} & 49\kw{}$\to$19\kw{} pruned, full & $-2.4$ Elo & $\ge 123$\kw{} only \\
Four extra rule groups & 123\kw{} dense, 30\kw{} st. & $-0.0059$ CE & Passed narrowly; unrun \\
Extra rules (SEE, X-ray, king) & 123\kw{} L16, 30\kw{} st. & $+0.0006$ CE & Neutral \\
Horizontal mirror augmentation & 123\kw{} L16, 30\kw{} st. & $+0.0052$ CE, $-0.43$ pp top-1 & Hurts (asymm.) \\
\midrule
\multicolumn{4}{@{}l}{\emph{Looped and block architecture variants}} \\
Deep supervision (all passes) & 123\kw{} L16, 30\kw{} st. & $+0.0219$ CE & Clearly worse \\
WhiteMatter KV mix~\cite{zhang2026whitematter} & 123\kw{} L16, 30\kw{} st. & $-0.0066$ / $-0.0047$ CE & Under bar, $2.1\times$ slower \\
Per-pass scale+shift adapters & 123\kw{} L16, 30\kw{} st. & $+0.0025$ CE & Worse \\
Gated / removed input injection & 123\kw{} L16, 30\kw{} st. & $+0.0099$ / $+0.0302$ CE & Plain add stays \\
RMSNorm + QK-norm + no bias & 123\kw{} L16, 30\kw{} st. & $-0.0032$ CE, $-0.07$ pp deep & Below 0.010 bar \\
SwiGLU / GEGLU FFNs & 123\kw{} L16, 30\kw{} st. & $-0.0038$ / $+0.0004$ CE & $4\times$ GELU stays \\
Unshared prelude + L8 + coda & 123\kw{} L16, 30\kw{} st. & $+0.0416$ CE & Clearly worse \\
Wider 64-dim policy keys & 123\kw{} L16, 30\kw{} st. & $+0.0112$ CE & 32-dim stays \\
MatFormer FFN / no-VO attn. & 123\kw{} dense, 30\kw{} st. & $+0.0305$ / $+0.0572$ CE & Clearly worse \\
\midrule
\multicolumn{4}{@{}l}{\emph{Pruning parent size and optimizer sweeps}} \\
$10\times$ pruning parent (regrow) & 16\kw{} L4, 30\kw{} st. & $+0.0139$ CE vs.\ $5\times$ & $5\times$ is peak \\
$10\times$ pruning parent (regrow) & 123\kw{} L16, 30\kw{} st. & $+0.0058$ CE vs.\ $4.94\times$ & $4.94\times$ is peak \\
$4.81\times$ pruning parent at 5\kw{} & 5\kw{} pruned, 30\kw{} st. & $+0.0970$ CE vs.\ $2.83\times$ & Zeroed 4 planes \\
Split QKV / zero 1D WD / WSD & 123\kw{} L16, 30\kw{} st. & $+0.0012$ / $-0.0014$ / $+0.0049$ CE & Neutral / worse \\
Peak LR $8\times 10^{-3}$ / $3.2\times 10^{-2}$ & 123\kw{} L16, 30\kw{} st. & $+0.0081$ / $+0.0116$ CE & $1.6\times 10^{-2}$ peak \\
\bottomrule
\end{tabular}

\vspace{3pt}
{\scriptsize
\begin{tabular}{@{}l@{\hspace{5pt}}>{\raggedright\arraybackslash}p{0.89\linewidth}@{}}
Bars & Keep bar $-0.005$~CE (dense), $-0.010$~CE (looped); 123\kw{} regrowth adopted at $-0.0063$~CE. \\
LR & Looped 979\kw{} $8\times 10^{-3}$ (12-loop: 11.2258 vs.\ 11.2266 at $4\times 10^{-3}$, 11.2330 at $1.6\times 10^{-2}$); 5\kw{}--16\kw{} $3.2\times 10^{-2}$ (52\kw{} dense, tied $1.6\times 10^{-2}$). \\
Key & L$k$ = $k$ loops, st.\ = steps, mom.\ = loop momentum, SF = Stockfish, puz.\ = puzzles, deep = deep-ply top-1, WDL/MLH = win-draw-loss/moves-left heads, WD = weight decay, WSD = warmup-stable-decay, no-VO = no value/output projections. \\
\end{tabular}}

\vspace{2pt}
{\scriptsize Screens are 30,000-step runs on 10\,M positions (lower CE is better). Full runs report 3-seed Stockfish~16 fits, except rows marked old from an earlier 500-game ladder.}
\end{table}

\end{document}